# STP: A Parameter-level Sharing CFD Surrogate Model for Steady and Transient Tasks

**Zhongqi Hu[1]**

## Abstract

Fluid dynamics surrogate models based on deep learning have developed rapidly, but current works focus solely on single task, either predicting steady convergent flow fields or inferring unsteady time sequences. In this paper, we propose the Steady-Transient Predictor (STP), a parameter-level sharing multi-task computational fluid dynamics (CFD) surrogate model for both steady and unsteady tasks. The STP has an architecture of two branched encoders, one shared processor, and two branched decoders. Its processor consists of multiple Transolver modules connected in series, which learn the spatial operators of the two-dimensional incompressible Navier-Stokes equations. Its decoder on the transient branch consists of multiple MeshGraphNet (MGN) modules connected in series, which learn the time-discrete integration operator. We employ a batch-level alternating training strategy, enabling it to balance performance across both tasks while avoiding catastrophic forgetting. STP uses one set of trainable parameters to simultaneously solve both steady and transient tasks. The results show that STP successfully captured flow patterns in both tasks sharing one checkpoint, but few bad cases exist. We also trained the STP on two independent processors as an ablation experiment. The results showed that the shared architecture reduced the number of parameters by 24.05%, while improving accuracy by 7.87% for steady tasks. However, in transient tasks, accuracy for single-step predictions decreased by 11.91%, and the long-term extrapolation divergence rate increased by 33.91%. The model capability of STP, including the precision of physical field prediction and the ability to resist error accumulation and pattern collapse during autoregressive rollout, requires further research and optimization.

Keywords: Deep Learning, AI for CFD, Multitask Training, Parameter-level Sharing

## 1 Introduction

Numerical simulation methods play a crucial role in fluid mechanics and have made significant contributions to the prediction of flow fields around aerospace vehicles, the design and optimization of aerodynamic shapes, and the solution of complex scientific and engineering problems such as chemical reaction diffusion and multiphase flow. Although traditional numerical simulation methods, such as the finite element method and the finite volume method, offer the advantages of high accuracy and strong stability, the increasing number of grid elements and the expanding design space dimensions result in high computational costs and lengthy computation times, which limit their application in time-sensitive tasks such as real-time prediction, closed-loop control, and optimization design across the full parameter space.

In recent years, the rapid development of deep learning [1-2] has fundamentally transformed the paradigm of scientific computing and injected new momentum into computational fluid dynamics. Neural surrogate models possess the ability to fit systems of partial differential equations (PDEs); by learning complex nonlinear mappings on the spatiotemporal fields of physical states through an end-to-end approach, they significantly enhance inference speed and have emerged as strong candidates to replace traditional numerical solvers. Among the various architectures, Convolutional Neural Networks (CNNs), Vision Transformers (ViTs), Neural Operators (NOs), and Graph Neural Networks (GNNs) have been extensively studied to explore their applications in flow field feature extraction and pattern recognition.

However, existing deep learning models in the AI4CFD field exhibit significant divergence in their design paradigms. Current research largely focuses on a single task mode: some studies address steady flow field prediction, learning static mappings from geometry and boundary conditions to the final converged state, while other studies address transient spatiotemporal inference, simulating the dynamic evolution of physical state-space fields starting from initial conditions and advancing through time steps under the constraints of boundary conditions and governing equations. In practical engineering, engineers often need to simultaneously obtain both the steady-state reference flow pattern under design conditions and the transient recovery process following disturbances in order to comprehensively evaluate the cruising performance and disturbance robustness of automobiles, ships, or aircraft. A pressing question is: Is it possible to use a single surrogate model with a single set of learnable parameters to simultaneously solve both steady prediction problems and transient rollout problems?

To address the aforementioned challenges, this paper proposes the Steady-Transient-Predictor (STP), a parameter-sharing multi-task neural network model. Its main contributions are summarized as follows:

1. General-purpose multi-task architecture: We find that unsteady PDEs can be mathematically decomposed into spatial operators and time-varying terms identical to those of steady PDEs. Therefore, drawing on the strengths of Transformer and GNN-like architectures, we constructed a parameter-sharing processor module that fits the spatial operator of the two-dimensional incompressible Navier-Stokes equations to learn physical eigen-representations and fluid dynamics pattern recognition; we also designed independent encoder and decoder branches tailored to the behavioral characteristics of steady prediction and transient inference tasks, respectively, and aligned their respective input and output feature dimensions. The transient decoder is capable of fitting time-discrete integral operators.

2. Heterogeneous Data Mixed Training Strategy: We propose a cross-domain, cross-time-domain multi-task joint training mechanism that simultaneously incorporates data batches from the steady-state convergent field prediction task and the unsteady time-series trajectory extrapolation task during the training phase. This ensures that the gradients (parameter update directions) within the shared processor remain balanced between the optimization objectives of the two tasks, effectively overcoming the catastrophic forgetting issue associated with two-stage training.

3. Experimental Validation: We compared the benchmark reproduction of native steady-state and unsteady-state expert models, conducted migration experiments where a steady-state expert model solved an unsteady task and an unsteady-state expert model solved a steady task, and evaluated STP's performance on both steady and transient tasks, on shared and independent spatial operators, demonstrating our model's multi-task compatibility.

This paper is structured as follows: Chapter 2 reviews the development and evolution of neural network models in the field of AI4CFD, as well as the limitations of multi-task extensions; Chapter 3 details the mathematical principles, model architecture, and training and inference strategies of STP; Chapter 4 presents the experimental design and analysis of results; and Chapter 5 summarizes the paper and outlines future work.

# 2 Related Works

Deep learning models in the field of computational fluid dynamics have undergone architectural evolution. Early convolutional neural networks (CNNs) extracted features from regular grids [3-4], but they struggled to generalize to unstructured grids or meshless computational domains, and their fixed-weight convolutional kernels were ill-suited for highly nonlinear scenarios. Recurrent neural networks (RNNs) can process time sequence [5-6], but they are not well-suited for modeling long-range dependencies and global interactions. The academic community has conducted extensive and in-depth research on AI4CFD models, leading to the development of various architectures.

## 2.1 Neural Operator

Neural Operators (NO) are based on the theory of operator mappings between two infinite-dimensional function spaces. By mapping input functions to a latent space and performing non-local information aggregation using global integration kernels in the frequency domain or kernel integration space, they achieve the ability to fit operators that are independent of the discrete grid [7]. The core advantages of the Neural Operator lie in its grid-independence and zero-shot super-resolution reconstruction capabilities; that is, after training on a low-resolution grid, it can directly infer high-resolution flow fields. Furthermore, due to the efficiency of frequency-domain convolution, its inference speed is extremely fast, and the time required to solve PDEs is reduced by several orders of magnitude compared to traditional numerical methods. Deep Operator Networks (DeepONet) use a backbone and branch neural networks to encode input functions and spatial features, respectively [8]. The Fourier Neural Operator (FNO) embeds a Fourier operator within the network to analyze spatial frequency-domain features [9]; the Laplace Neural Operator (LNO) integrates a Laplace operator to analyze time-series features [10]. The Laplace-Fourier Neural Operator (LFNO) [11] decouples the system response into steady-state and transient components; its steady-state branch employs the Fourier integral operator from FNO, while the transient branch adopts the LNO approach to extract poles and residuals along the time axis, representing the time evolution as a superposition of continuous basis functions. However, the discrete Fourier transform (FFT) operation of the LFNO is constrained by an orthogonal, regular grid and cannot be directly applied to complex CFD discretization domains.

Geo-FNO investigates the generalization of the FNO to complex geometries [12].

## 2.2 Physics-Informed Neural Network

Physics-Informed Neural Networks (PINNs) directly and explicitly embed the residuals, initial conditions, and boundary conditions of physical partial differential equations (PDEs) into the loss function [13]. Through an automatic differentiation mechanism, they compute the higher-order derivatives of physical quantities with respect to spatiotemporal coordinates, thereby constraining the optimization direction of network parameters in few-shot or no-shot scenarios. The PINN loss consists of two components: a data-fitting loss and a physical constraint loss. The advantages of PINN lie in its high level of physical interpretability and strict conservation law constraints, which eliminate the reliance on large-scale, high-fidelity CFD labeled data [14] and enable the solution of both the direct and inverse problems of spatiotemporal PDEs. The Graph-Physics Aware Recurrent Convolutional neural networks (G-PARC) embeds control equations in a hard-coded form into the model's core operators, such as gradients, derivatives, and integrals [15], ensuring that the network layers' raw predictions rigidly satisfy physical PDE constraints. This completely eliminates the generation of physically implausible results, optimizes the stability of long-term autoregressive simulations, and further enhances physical interpretability. However, a drawback of PINN is that its training process essentially involves solving a high-dimensional, highly non-convex, and ill-conditioned optimization problem, making it prone to getting stuck in local minima or trivial solutions, and resulting in slow convergence when dealing with conditions such as high-Reynolds-number turbulence and high-gradient boundary layers.

## 2.3 Graph Neural Network

A classical Graph Neural Network (GNN) [16] consists of an encoder-processor-decoder architecture. It iteratively updates physical states within a topology composed of nodes and edges through message-passing mechanism [17], seamlessly mapping the adjacency relationships between nodes in an unstructured grid to a topological graph structure [18-22]. GNNs are natively suited for unstructured grids and complex, irregular geometries; they can accurately preserve the local characteristics of wall-adhering boundary layer grids and possess extremely strong geometric generalization capabilities and the ability to propagate anisotropic physical quantities. GNN-based models have been widely applied to fluid flow problems [23-28], particularly in capturing flow patterns and predicting aerodynamic forces in industrial-scale external flow fields, such as aircraft airfoils and internal flow channels in automobiles or engines [29-31]. MeshGraphNet (MGN) is a seminal work in applying GNNs to scientific computing problems [32]. MGN pioneered the modeling of two types of topological connection relationships, mesh edges and world edges, to fully capture the interactions between nodes. However, as graph scale and message-passing depth increase, GNNs are prone to oversmoothing [33], which limits the expansion of the receptive field. For large-scale 3D meshes with over a million elements, the message-passing process in the topological graph incurs significant CPU/GPU memory overhead and communication latency, leading to an increase in training difficulty.

## 2.4 Transformer-based Architecture

Transformer has provided inspiration for physics solvers, as its self-attention mechanism inherently supports the modeling of global, long-range interactions between nodes [34]. However, when the number of nodes increases dramatically, the computational resources and time required due to the quadratic complexity of node-level fully connected Transformers become unacceptable. The Transolver series of models [35-37], developed by the THUML Lab, feature an architecture similar to a series of multi-layer PreNorm Transformer modules. Its core innovation lies in replacing the native Transformer's standard self-attention layers with physical attention layers. Through physically-aware slicing operations, a vast number of discrete nodes are adaptively aggregated into slice-level physical state tokens (where the number of slices is far smaller than the number of nodes) based on the similarity of their physical eigenstates (rather than continuous spatial partitioning). Self-attention computations are then performed between slices, and finally, the slice states, which have undergone global interactions, are mapped and broadcast back to the original nodes. The Transolver series of models combines the powerful long-range dependency representation capabilities of attention mechanisms with global receptive fields, high computational efficiency, and geometric generalization capabilities, enabling them to directly process ultra-large-scale unstructured mesh and point cloud data, ranging from millions to hundreds of millions of points in industrial production tasks. Their limitations include a relatively large number of model parameters, a heavy reliance on training with extensive high-quality CFD datasets, and weaker physical interpretability and explicit conservation constraints compared to PINN.

## 2.5 Local-Global Integrated Model

Recently, by integrating the message-passing mechanism of GNNs with the self-attention mechanism of Transformers, breakthrough progress has been made in combining local feature accuracy with global propagation computations. Local–Global Graph Transformer (LGGT) [38] collaboratively designs short-range message passing and long-range attention, deploying a Performer module to reduce complexity to linear [39]. LGGT employs a two-stage training method: the first stage learns single-step or short-step precise fitting, while the second stage trains multi-step extrapolation and noise-resistant fine-tuning. MeshGraphNet-Transformer (MGN-T) [40] is a classic encoder-processor-decoder architecture that performs local updates via MPNN encoders and decoders and enables global interactions through a physical attention processor. These works optimize the ability of CFD neural network models to model global long-range dependencies without losing local details. All of these models are trained specifically for steady-state prediction or transient time-sequence rollout and cannot solve both steady-state and transient problems simultaneously with a single set of parameters. The NVIDIA PhysicsNeMo Lab further investigated the Transolver architecture [41] and found that it can perform transient simulations via autoregressive time steps and has been applied to automotive engineering problems such as capillary bottom-filling simulations and collision dynamics prediction [42]. However, these efforts involve architecture-level transfer, and the parameters and weights within the model still require retraining. Our work achieves multi-task parameter-level sharing across different time domains.

# 3 Method

We focus on developing a neural network architecture that uses the same set of trainable parameters to simultaneously solve the problem of predicting steady flow fields and inferring spatiotemporal trajectories. To achieve this goal, the model must have task-independent encoders and decoders that adapt the input channels of the raw data and the output channels of two scenarios, while sharing a core processor that learns the spatial operator components of the same physical governing equations.

## 3.1 Problem Definition

We consider steady-state PDEs as a mathematical representation of time-irrelevant prediction:

$$\mathcal{L}[q(x)] = f(x), x \in \Omega$$

$$\mathcal{B}[q(x)] = b(x), x \in \partial\Omega$$

And the unsteady form for spatiotemporal inference:

$$\frac{\partial q(t,x)}{\partial t} + \mathcal{L}[q(t,x)] = f(t,x), t > 0, x \in \Omega$$

$$q(0,x) = q_0(x), x \in \Omega$$

$$\mathcal{B}[q(t,x)] = b(t,x), t > 0, x \in \partial\Omega$$

Where $x$ denotes spatial coordinates, $t$ denotes time, $\Omega$ denotes the spatial domain of the physical field, $\partial\Omega$ denotes the boundary of the domain, $q$ denotes the state of the physical quantity, $q_0$ denotes the initial condition, $f$ denotes the external forcing term, $b$ denotes the boundary condition, $\mathcal{L}$ denotes the spatial operator modeled by our neural network, and $\mathcal{B}$ denotes the boundary operator.

Mathematically, the spatial operator $\mathcal{L}$ and the boundary operator $\mathcal{B}$ for steady PDEs are identical to those for unsteady PDEs. A steady-state solution $q_s(x)$, if it exists, must satisfy $\frac{\partial q}{\partial t} = 0$, i.e., $\mathcal{L}[q_s] = f_s(x)$, therefore, a steady PDE can be regarded as the limit of an unsteady PDE as $\frac{\partial q}{\partial t} \to 0$. An unsteady PDE can be decomposed into a time term $\frac{\partial q}{\partial t}$, a spatial term $\mathcal{L}[q]$, and an external forcing $f$, or further decomposed into the spatial term of a second-order PDE:

$$\frac{\partial q}{\partial t} = -\kappa \cdot \nabla q + \nu \nabla^2 q + S(t,x,q)$$

Where $-\kappa \cdot \nabla q$ is the first-order spatial convection term, $\nu \nabla^2 q$ is the second-order spatial diffusion term, and $S(t,x,q)$ is the spatiotemporal source or reaction term. This can be expressed clearer using the semi-discrete method: first, discretize space to obtain a system of ODEs, where the time term is $\frac{dq}{dt}$, and the spatial terms and the discretized boundary conditions are all included within $\mathcal{F}$:

$$\frac{dq}{dt} = \mathcal{F}(t,q)$$

This provides the theoretical basis for our “shared backbone + branched head”

architecture, in which the processor computes the spatial terms and the transient task decoder computes the temporal terms.

Both our steady and unsteady tasks are defined on the two-dimensional incompressible Navier-Stokes equations. The two-dimensional incompressible N-S equations are essentially a parabolic-elliptic hybrid system: the velocity field exhibits parabolic behavior in its spatiotemporal evolution, combining the parabolic characteristics of viscous diffusion with the hyperbolic characteristics of convection-dominated flow at high Reynolds numbers, whereas the pressure Poisson equation, derived from the incompressibility constraint, exhibits elliptic characteristics, causing the pressure to exhibit a global, instantaneous response across the spatial domain. The two-dimensional incompressible Navier-Stokes equations consist of the continuity equation and the momentum equation. For Newtonian fluids in the absence of external volume forces, their vector forms are as follows:

Continuity Equation (Conservation of Mass):

$$\nabla \cdot u = 0$$

Equation of Momentum (Newton’s Second Law):

$$\frac{\partial u}{\partial t} + u \cdot \nabla u = -\frac{1}{\rho}\nabla p + \nu \nabla^2 u$$

We clearly see that the unsteady, incompressible N-S equations can be factored by rearranging terms into derivatives and spatial differential operators (convection, pressure gradient, viscous diffusion, et al):

$$\frac{\partial u}{\partial t} = \mathcal{N}(u, p) = -u \cdot \nabla u - \frac{1}{\rho}\nabla p + \nu \nabla^2 u$$

Setting the time term $\frac{\partial u}{\partial t}=0$, the steady-state incompressible N-S equations reduce to $\mathcal{N}(u, p)=0$.

Predicting the steady state is actually searching the zero points of the operator, while inferring transient sequence is integrating the spatial operator over time. In the airfoil flow field scenario, the model fits the mapping $f$:

$$f: (\mathcal{G}, b) \rightarrow u(x)$$

Essentially, this involves finding the steady-state solution to $\mathcal{N}(u, p)=0$, where $\mathcal{G}$ denotes a discrete unstructured grid.

In the task of flow around a cylinder, the model fits the mapping $g$:

$$g: u(t, x) \rightarrow u(t + \Delta t, x)$$

Which is equal to an approximate discrete-time integrator:

$$u^{(k+1)} = u^{(k)} + \int_{t^{(k)}}^{t^{(k+1)}} \mathcal{N}(u, p)dt = u^{(k)} + \mathcal{N}(u, p)\Delta t$$

## 3.2 Model Architecture

Steady-Transient-Predictor (STP) consists of three components and five modules: two independent encoders, one shared processor, and two independent decoders.

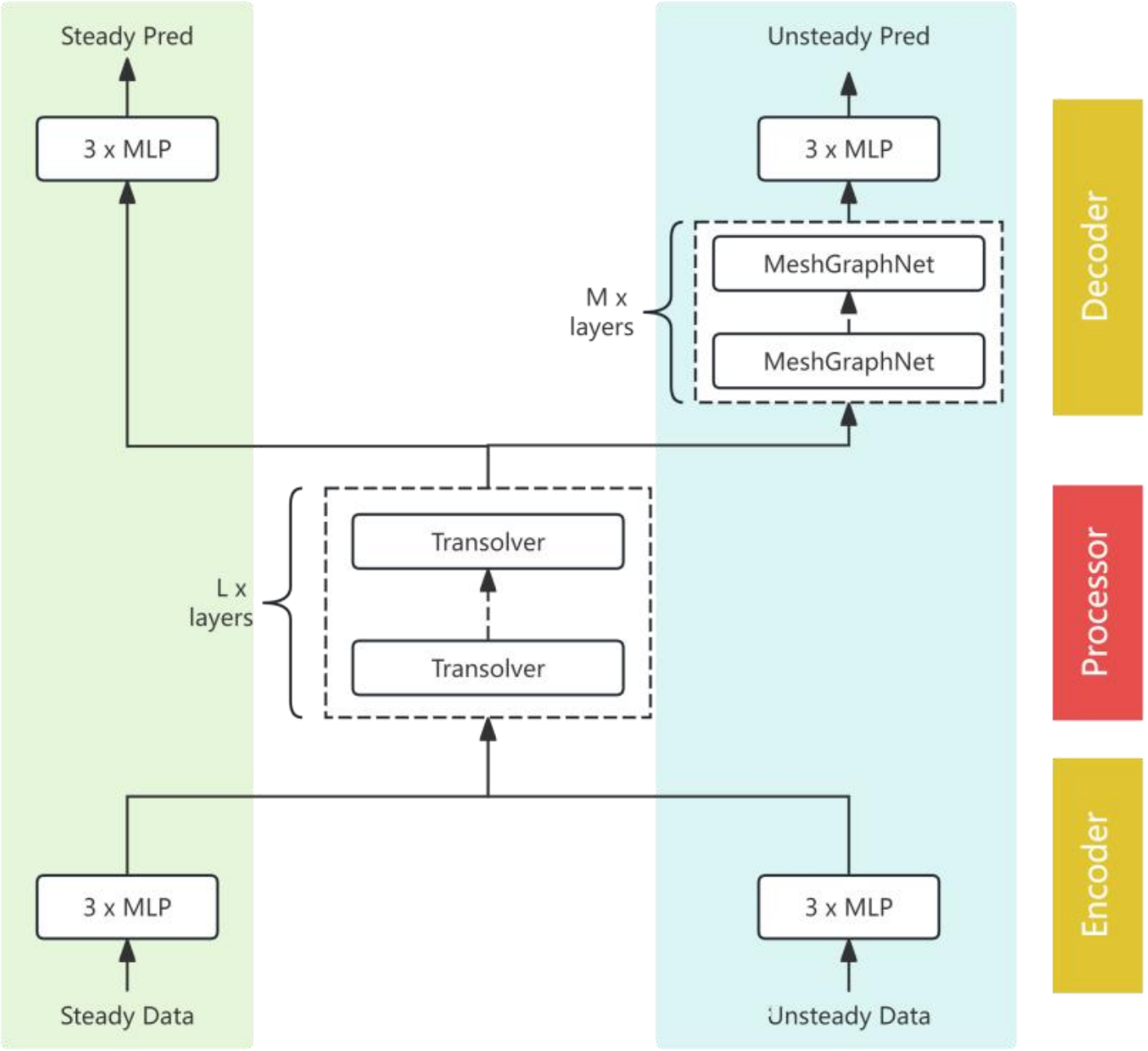

**Fig.1 Model Architecture Diagram of STP**

The specific structure of the Transolver physical slicing self-attention network layer is in [35], while the detail of the MeshGraphNet block is in [32].

### 3.2.1 Branched Encoders

Each encoder consists of a multilayer perceptron (MLP). For the steady encoder, the input dimension corresponds to the dimension of the raw data of the steady task, and the transient encoder align the unsteady task. The output dimension of both encoders is equal to the feature dimension of the latent space vector, which is the input dimension of the shared processor.

$$H^{(0)} = \begin{cases} MLP_{encoder}^{steady}([X \parallel U_{input}^{steady}]), for\ steady\ task \\ MLP_{encoder}^{unsteady}([X \parallel U_{input}^{unsteady}]), for\ unsteady\ task \end{cases}$$

Where $X$ represents spatial geometric attributes (such as the Cartesian coordinates of nodes), $U$ is the input physical features, and $H^{(0)}$ is the encoder's output, that is also the input to the first Transolver module in the shared processor. The dimension of $H^{(0)}$ must be equal to the dimension of the hidden layer as configured, and $[\cdot \parallel \cdot]$ denotes channel concatenation along the feature dimension.

### 3.2.2 Shared Processor

The shared processor consists of L layers of Transolver blocks [35] connected in series, with the input and output dimensions of each Transolver blocks corresponding to the feature dimensions in the latent space. Both the forward and backward propagations for steady and transient tasks pass through the shared processor. Through a batch-level alternative training strategy, the approach avoids catastrophic forgetting that might result from training either task first, thereby enabling joint training across both tasks.

Let $H^{(l)}$ denote the feature vector output by the $l$th layer of Transolver block. Internally, each layer consists of a physical slicing self-attention mechanism and a

Feed-Forward Network (FFN), utilizing PreNorm and residual connections:

$$\widehat{H}^{(l)} = PhyAtt(LN(H^{(l-1)})) + H^{(l-1)}, 1 \leq l \leq L$$

$$H^{(l)} = FFN(LN(\widehat{H}^{(l)})) + \widehat{H}^{(l)}, 1 \leq l \leq L$$

The core operators of the physical slicing self-attention layer include physical slice aggregation, scaled dot-product attention (SDPA), and spatial field restoration. The input feature of the PhyAtt layer is the output of the previous Transolver block after layer normalization, denoted as x:

Multi-head splitting of feature vectors:

$$x^{(mh)} = Linear^{(mh)}(x)$$

Slice reparameterization:

$$w = softmax(\frac{Linear^{(ps)}(x^{(mh)})}{\tau})$$

Calculate the physical states of the slices:

$$s_j = \frac{\sum_{i=1}^{N} w_{i,j} x_i^{(mh)}}{\sum_{i=1}^{N} w_{i,j}}, 1 \leq j \leq M$$

Where $x^{(mh)}$ denotes the vector of inputs to the PhyAtt layer that have undergone multi-head splitting, $Linear^{(mh)}$ is the multi-head splitting linear layer, with dimensions ranging from D to D×H, $\tau$ denotes temperature, $w$ denotes the slice weights, $Linear^{(ps)}$ is the linear layer that computes the slice weights, with dimensions ranging from D to M, $s$ denotes the physical state vector of the slice, N denotes the number of nodes, and M denotes the number of slices.

Next, following the standard SDPA procedure, the output features which are composed of the self-attention results for each head, are computed as follows:

$$q, k, v = Linear(s)$$

$$s' = softmax(\frac{qk^T}{\sqrt{D}})v$$

Remap M slice states after attention computation and broadcast them back to N spatial physical nodes:

$$x^{(out)} = ws'$$

Finally, concatenate the multi-head features of $x^{(out)}$, with the output dimension being (B, N, D×H).

### 3.2.3 Branched Decoders

Each decoder consists of a post-processing module and an MLP output head. The steady decoder uses a single MLP to directly project latent space features onto the output dimension of the steady prediction task, while the transient decoder first calculates trajectory inference features on the graph topology of the grid via the message-passing mechanism of the MGN module [32], and then uses an MLP to project hidden feature vectors onto the output of the unsteady task.

For the prediction of convergent solutions in steady flow fields, the physical state of the flow field is directly projected by an MLP:

$$\widehat{Y}^{steady} = MLP_{decoder}^{steady}(H^{(L)})$$

For the temporal evolution of unsteady problems, MGN layers reintroduce local graph topological connections. This approach fits the change in the physical state of the flow field, $\Delta U$, rather than directly predicting the physical state $U$, thereby aligning with the mathematical definition of the problem and avoiding divergence.

MGN first computes the features of each edge in the topology graph:

$$e_{i,j} = MLP^{(edge)}([h_i^{(L)} \parallel h_j^{(L)} \parallel u_{i,j}^{(edge)}]), \{i,j\} \in G$$

Next, update the features of each node (note that the actual aggregation algorithm may not be summation), where $\mathcal{N}(i)$ denotes all neighbors of each node:

$$m_i = \sum_{j \in \mathcal{N}(i)} e_{i,j}$$

Then, a residual connection is performed (the features of Transolver and MGN on the same node are concatenated):

$$h_i^{MGN} = MLP^{(node)}([h_i^{(L)} \parallel m_i]) + h_i^{(L)}$$

Finally, the result is output through an MLP:

$$\widehat{Y}^{unsteady} = U^{(k+1)} - U^{(k)} = MLP_{decoder}^{unsteady}(H^{MGN})$$

Where $\widehat{Y}^{unsteady}$ represents a variation of the physical state of the flow field between the time step t and t+1.

## 3.3 Training Strategy

We selected the AirfRANS dataset [43] on airfoil flow fields as the benchmark for steady-state predictions, and the Cylinder Flow dataset [32] on flow around a cylinder as the benchmark for unsteady inference. AirfRANS consists of unstructured grids with an average of 180,000 nodes per case (in vtu/vtp format). The “full train” group contains 800 cases; we sequentially divided the first 720 samples into the training set, the next 80 samples into the validation set, and the 200 samples in the “full test” group into the test set. Cylinder Flow consists of graph-structured data with an average of 1,885 nodes per sample, including a training set of 1,000 samples, a validation set of 100 samples, and a test set of 100 samples; each sample is a spatiotemporal state sequence of 600 steps in length.

We employ a batch-level alternating training strategy [44] to endow the model's core processor with multimodal capabilities. Within each epoch, we alternately load one batch each of AirfRANS data and Cylinder Flow data, thereby avoiding the catastrophic forgetting issue associated with traditional two-phase training [38].

For the cylinder flow task, a single-step strategy is used during training, while a 600-step autoregressive rollout during testing; thus, its sample size is 600,000, which is far greater than the 720 samples in the aircraft flow field task. To ensure a 1:1 batch-alternating training ratio, the AirfRANS training set is loaded recurrently, with the number of repetitions determined by the number of batches in the cylinder flow data. Since the aircraft flow dataset contains approximately 180,000 nodes per image, roughly 100 times the average of 1,885 nodes per image in the cylinder flow dataset, thus, the repeated loading of aircraft flow mesh images became a training time bottleneck at the training strategy level. Therefore, we increased the batch size to 2 for AirfRANS and 128 for Cylinder Flow (determined through experiments to strike a balance between speed and GPU memory usage) to accelerate training.

For the airfoil flow field, the training loss is defined as follows: In the normalized space obtained by projecting the raw data through preprocessing, the mean squared error (MSE) between the predicted physical quantities $\bar{y}_{i,d}^{pred}$ and the ground truth $\bar{y}_{i,d}^{gt}$ at each node is calculated, this is then averaged across the four output dimensions to obtain a scalar value, which is the sum of the volumetric loss and the surface loss:

$$\mathcal{L}_{air}^{vol} = \frac{1}{D}\sum_{d=1}^{D}(\frac{1}{N^{vol}}\sum_{i\in\mathcal{V}}(\bar{y}_{i,d}^{pred} - \bar{y}_{i,d}^{gt})^2), \bar{y}_{i,d}^{gt} \sim N(0, 1^2)$$

$$\mathcal{L}_{air}^{surf} = \frac{1}{D}\sum_{d=1}^{D}(\frac{1}{N^{surf}}\sum_{i\in\mathcal{S}}(\bar{y}_{i,d}^{pred} - \bar{y}_{i,d}^{gt})^2), \bar{y}_{i,d}^{gt} \sim N(0, 1^2)$$

$$\mathcal{L}_{air} = \mathcal{L}_{air}^{vol} + \alpha\mathcal{L}_{air}^{surf}$$

Where $\mathcal{L}$ represents the loss, N is the total number of nodes, and D is the dimension of the output channels ($u, v, p, \nu_t$). “vol” denotes the interior of the flow domain, “surf” denotes the wing surface, $\mathcal{V}$ is the set of nodes inside the flow domain, $\mathcal{S}$ is the set of nodes on the wing surface, “i” denotes the node index, “d” denotes the dimension index of the physical state, and $\alpha$ is the regularization coefficient that defines the weights of the volume and surface components in the combined loss (default is 1).

For flow around a cylinder, the training loss is defined as the mean squared error between the predicted physical quantities and the true values at each node within the flow domain and at the outlet boundary, averaged over each output dimension in the normalized space:

$$\mathcal{L}_{cyl} = \frac{1}{D}\sum_{d=1}^{D}(\frac{1}{N^{fluid} + N^{output}}\sum_{i\in\mathcal{V}\uplus\mathcal{O}}(\bar{y}_{i,d}^{pred} - \bar{y}_{i,d}^{gt})^2), \bar{y}_{i,d}^{gt} \sim N(0, 1^2)$$

Every 2 batches (one for each task) constitutes one step, and the total loss is defined as the weighted sum of the losses from the two tasks:

$$\mathcal{L}_{total} = \lambda_{air}\mathcal{L}_{air} + \lambda_{cyl}\mathcal{L}_{cyl}$$

We found that $\mathcal{L}_{air}$ and $\mathcal{L}_{cyl}$ are on the same order of magnitude, therefore, we set $\lambda_{air}$=1 and $\lambda_{cyl}$=1 to balance the contributions of $\mathcal{L}_{cyl}$ and $\mathcal{L}_{air}$ to the training loss. This prevents the model’s optimization from being completely dominated by the task with the larger loss value, otherwise, the task with the smaller loss value would be neglected, resulting in very poor prediction performance.

### 3.4 Evaluation Metrics

During the evaluation phase, we disabled the gradient and froze the model parameters to test the steady-state and transient performance of STP, respectively.

We use the arithmetic mean of the RMSE loss between the predicted and actual values of four variables: the x-component velocity $u$, the y-component velocity $v$, the static pressure $p$, and the kinematic viscosity coefficient $\nu_t$, at each node within the flow domain across all test set samples in AirfRANS as the evaluation criterion for steady-state tasks (all values are normalized):

$$\mathcal{L}_{air}^{(var)} = \frac{1}{M}\sum_{j=1}^{M}\sqrt{\frac{1}{N^{vol}}\sum_{i\in\mathcal{V}}(\bar{y}_{i,var}^{pred} - \bar{y}_{i,var}^{gt})^2}, var \in [u, v, p, \nu_t], \bar{y}_{i,var}^{gt} \sim N(0, 1^2)$$

We use a free autoregressive decoding strategy for temporal inference in Cylinder Flow, and evaluate the unsteady task based on the arithmetic mean of the RMSE loss between the predicted and actual values at all internal and outlet nodes at each time step, calculated across all test set samples (all values are normalized):

$$\mathcal{L}_{cyl}^{(t)} = \frac{1}{M}\sum_{j=1}^{M}\sqrt{\frac{1}{2}\sum_{var\in[u,v]}(\frac{1}{N^{fluid} + N^{output}}\sum_{i\in\mathcal{V}\uplus\mathcal{O}}(\bar{y}_{i,var}^{pred} - \bar{y}_{i,var}^{gt})^2)}, \bar{y}_{i,var}^{gt} \sim N(0, 1^2)$$

In the two equations above, “var” represents a physical state variable, “j” denotes a test sample, M is the number of samples in the test set, t is the time step, and T is the length of the time sequence, i.e. rollout horizon. In the Cylinder Flow dataset, T=600. We select t=1, 50, 600 to evaluate the model’s single-step, short-term, and long-term inference capabilities.

## 4 Experiments

### Note on Figure Availability

*Due to the confidentiality and security policies of the host company during the industrial internship, no files (including model checkpoints, generated figures, documents) are permitted to be exported from the work computer. All training and visualization were performed on an 8 × NVIDIA A100 (40GB) cluster. The visualization scripts are stored in the internal code repository, but the generated figures and model weights cannot be released. Because the local single-GPU RTX4060 (8GB) cannot complete the training, the figures cannot be regenerated locally. Therefore, Figs.2-29 are retained as caption-only placeholders to preserve the manuscript structure and cross-references; no image data are presented for these figures. The numerical results and tables remain available. We sincerely apologize for this unavoidable limitation and thank the readers for their understanding.*

We first replicated the performance of Transolver [35] in steady-state prediction on the AirfRANS dataset and the performance of MeshGraphNet [32] in unsteady time-sequence inference on the Cylinder Flow dataset, serving as benchmarks for expert models in their respective native domains. Transolver was trained for 800 epochs with a learning rate of 1e-3; MGN was trained for 200 epochs with a learning rate of 1e-4, early stop mechanism was enabled with the patience of 20 epochs.

We designed migration experiments to evaluate the generalization capabilities of steady-state expert models on unsteady time-step inference tasks and transient expert models on steady flow field prediction tasks after simple adaptation, modification, and retraining of their parameters. Although the Transolver model was natively designed to predict convergent flow fields, the Transformer architecture is naturally suited for autoregressive generation. Therefore, Transolver's single-step prediction can be converted to an autoregressive mode by adopting a sliding window algorithm. This approach maintains a fixed-length queue of size k, storing the historical sequence of flow field states as input, and outputs a prediction of the next flow field state for unsteady trajectory inference, with the first k steps transitioned using the initial value replication method. This experiment was trained for 50 epochs with a learning rate of 1e-3, and an early stop patience of 10 epochs.

The MGN model is designed for inferring unsteady time steps, however, the steady flow field can be regarded as a quasi-static state that evolves from the initial conditions and eventually converges. CFD numerical solvers also employ a pseudo-time-step iterative method to find a converged solution for steady flow fields. "Convergence" is defined as the variation in all output feature channels between the kth and (k+1)th time step being less than a threshold, set at $\varepsilon$=1e-3. The MGN employs a pseudo-time-step iterative method, using the convergence threshold as a criterion for reaching an approximate steady state and setting a maximum number of iterations to prevent infinite iteration. To conduct migration experiments, the input and output dimensions of the encoder and decoder must be adapted. Training is performed for 100 epochs with a learning rate of 2e-4, early stop patience is 10.

We alternately train on data batches from steady-state and unsteady-state tasks, enabling the STP to simultaneously perform steady-state convergence field prediction and transient time-sequence autoregressive inference using a single set of parameters. Training is conducted for 100 epochs, with a learning rate of 1e-4 for the processor and 5e-4 for encoders and decoders, early stop patience is 10. We also trained a STP model whose processor modules (Transolver blocks) are completely independent as an ablation experiment to measure the influence of the shared architecture.

*Note: The images for Figs.2-29 are unavailable due to the confidentiality restriction described in the Note on Figure Availability at the beginning of Section 4.*

**Fig.2 Training Loss and Validation Loss Curves of Shared-STP**

**Fig.3 Training Loss and Validation Loss Curves of Independent-STP**

We configured the same hardware and computing power for each group of experiments at training stage, using data parallel training with 8 NVIDIA A100 GPUs, each with 40 GB of video memory. The shared STP has 7.35M learnable parameters, while the independent STP has 9.68M learnable parameters.

**Tab.1 per-variable RMSE in the normalized space for steady-state flow field prediction by each model on the AirfRANS dataset**

| Model | $u$-RMSE | $v$-RMSE | $p$-RMSE | $\nu_t$-RMSE |
| --- | --- | --- | --- | --- |
| Transolver | 0.0299 | 0.0246 | 0.0394 | 0.0645 |
| MGN* | 79.73 | 52.54 | 167.37 | 79.83 |
| STP(Independent) | 0.1771 | 0.2124 | 0.1207 | 0.1924 |
| STP(Shared) | 0.1621 | 0.2044 | 0.1381 | 0.1427 |

**Tab.2 RMSE at key steps for spatiotemporal autoregressive inference by each model on the Cylinder Flow dataset**

| Model | RMSE@1 step | RMSE@50 steps | RMSE@600 steps |
| --- | --- | --- | --- |
| Transolver* | 0.05676 | 0.27641 | 0.50535 |
| MGN | 0.00236 | 0.01084 | 0.04670 |
| STP(Independent) | 0.00747 | 0.03339 | 0.13411 |
| STP(Shared) | 0.00836 | 0.04328 | 0.39860 |

As shown in Table 1 and 2, Transolver demonstrated excellent steady-state prediction performance and accurately predicted the physical state of the flow field, while MGN exhibited stable transient inference performance and maintained high fidelity in autoregressive rollout over a 600-step horizon, providing an effective and reliable baseline for following experiments.

**Fig.4 Transolver on an AirfRANS case: x and y component of velocity**

**Fig.5 MGN on a Cylinder case: x and y component of velocity (t=1)**

**Fig.6 MGN on a Cylinder case: x and y component of velocity (t=50)**

**Fig.7 MGN on a Cylinder case: x and y component of velocity (t=600)**

**Fig.8 Accumulation curves of RMSE over steps on the Cylinder test set of MGN**

The steady-state migration of MGN using the pseudo-time step iteration method did not show a satisfactory result, the predicted flow field is completely distorted, and all examples in the training and evaluation processes failed to converge, with calculations ending only after reaching the maximum number of iterations. This may be due to the relatively large number of nodes (~180k) in a single AirfRANS graph and the relatively small message passing depth of 4 (the native MGN has a MP depth of 15, but after the graph size increases by about two orders of magnitude, the GPU memory cannot support this hyperparameter; we set the maximum MP depth at 4 to avoid GPU memory overflow during training and inference), resulting in insufficient node feature transmission and updating. The unsteady-state migration of Transolver using the sliding window autoregressive method preformed poorly as well, the inference diverges rapidly. We speculate that this is due to the lack of a local message passing mechanism, which loses the topological dependencies between nodes in regions with large gradients in the physical state of the flow field or near the solid surface boundary layer.

**Fig.9 MGN on an AirfRANS case: x and y component of velocity**

**Fig.10 Transolver on a Cylinder case: x and y component of velocity (t=1)**

**Fig.11 Transolver on a Cylinder case: x and y component of velocity (t=50)**

**Fig.12 Transolver on a Cylinder case: x and y component of velocity (t=600)**

**Fig.13 Accumulation curves of RMSE over steps on the Cylinder test set of Transolver**

For the STP model, all L layers of which Transolver blocks used as spatial operator modules are completely shared, its performance in steady-state prediction tasks is better than that of the MGN migration experiment, but not as good as the native performance of Transolver. In spatiotemporal rollout tasks, its single-step prediction and short-term inference performance is better than that of the Transolver migration experiment, but not as good as the native performance of MGN. In terms of the accumulation of autoregressive evolution errors in transient tasks, STP's single-step and short-term prediction show relatively large errors but correct pattern recognition, while long-term extrapolation diverges. This indicates that the "branch-share-branch" architecture of STP can learn the shared spatial features between the two tasks, but the design of fully shared processors may prevent the model from learning specialized spatial information for scenarios such as wing or cylinder flow around.

**Fig.14 Shared-STP on an AirfRANS case: x and y component of velocity**

**Fig.15 Shared-STP on a Cylinder case: x and y component of velocity (t=1)**

**Fig.16 Shared-STP on a Cylinder case: x and y component of velocity (t=50)**

**Fig.17 Shared-STP on a Cylinder case: x and y component of velocity (t=600)**

**Fig.18 Accumulation curves of RMSE over steps on the Cylinder test set of Shared-STP**

We quantitatively investigated the impact of processor sharing on evaluation metrics by training STP models with independent spatial operator modules. Compared to the independent STP, the shared STP reduced training parameters by 24.05% and lowered the arithmetic mean RMSE error for all variables by 7.87% on the AirfRANS flow field prediction task (Shared-STP: 0.161825; Independent-STP: 0.175650; Transolver: 0.039600). On the Cylinder Flow task, the RMSE loss for single-step prediction increased by 11.91% (Shared-STP: 8.36e-3; Independent-STP: 7.47e-3; MGN: 2.36e-3). The autoregressive extrapolation divergence coefficient (defined as the average multiplier by which the extrapolation loss increases per step, minus 1) increased by 33.91% (Shared-STP: 6.472e-3; Independent-STP: 4.833e-3; MGN: 4.996e-3). The results indicate that the single-step prediction accuracy of Shared-STP is similar to that of Independent-STP, but there is a significant difference in the stability of autoregressive inference for long time sequences.

**Fig.19 Independent-STP on an AirfRANS case: x and y component of velocity**

**Fig.20 Independent-STP on a Cylinder case: x and y component of velocity (t=1)**

**Fig.21 Independent-STP on a Cylinder case: x and y component of velocity (t=50)**

**Fig.22 Independent-STP on a Cylinder case: x and y component of velocity (t=600)**

**Fig.23 Accumulation curves of RMSE over steps on the Cylinder test set of Independent-STP**

The Cylinder Flow dataset contains some hard samples, most of which share the common characteristics of a large cylinder radius and the cylinder surface being close to one of the wall surfaces. Shared-STP tends to incorrectly predict high-velocity regions at the outlet boundary; this error propagates upstream as the time step progresses, causing a sharp increase in losses and pattern collapse. Our analysis indicates that the flow field gradient in the narrow channel is large, the Reynolds number for the large cylinder is high, and the flow approaches turbulent conditions; this may have caused the spatial operator to incorrectly predict a positive u-direction high-speed region at the outlet. Since we have neither explicitly embedded geometric information in MGN nor employed constraints based on physics-based differential equations, such as mass conservation, in the loss function, this spurious perturbation does not flow downstream out of the computational domain but instead propagates upstream, contaminating the wake region. The time-integration operator then continuously accumulates this error during the autoregressive inference process, ultimately leading to divergence.

**Fig.24 Shared-STP on a Cylinder hard sample: x and y component of velocity (t=1)**

**Fig.25 Shared-STP on a Cylinder hard sample: x and y component of velocity (t=50)**

**Fig.26 Shared-STP on a Cylinder hard sample: x and y component of velocity (t=600)**

Independent-STP performed obviously better than the shared version on these hard samples. Although high-speed perturbations in the positive u direction were also present in the exit region, pattern failure was controlled more stably. This indicates that learning the geometric details specific to different tasks is a key factor determining test results; however, there remains work for further optimization of the STP model architecture.

**Fig.27 Independent-STP on a Cylinder hard sample: x and y component of velocity (t=1)**

**Fig.28 Independent-STP on a Cylinder hard sample: x and y component of velocity (t=50)**

**Fig.29 Independent-STP on a Cylinder hard sample: x and y component of velocity (t=600)**

# 5 Conclusion

We propose a parameter-level shared multi-task architecture called Steady-Transient-Predictor (STP) for different time states in the field of deep learning surrogate models for computational fluid dynamics. STP maps heterogeneous inputs to the mutual latent feature space through branched encoders composed of MLPs. STP solves the spatial operator of both tasks, which are governed by the same physical PDE, through a shared processor composed of L layers of Transolver physical-slicing self-attention modules, in an attempt to capture and characterize their similar flow patterns. STP uses the steady-branch decoder, which is composed of an MLP, to output steady-state predictions, and uses the transient-branch decoder, which is composed of M layers of MGN modules connected in series with an MLP behind them, to execute transient autoregressive rollout.

We used the AirfRANS two-dimensional airfoil flow field dataset as the benchmark for the steady-state task and the Cylinder Flow dataset as the benchmark for the unsteady-state task. We conducted replication experiments for the expert model Transolver (for the steady-state task) and the expert model MGN (for the unsteady-state task) in their respective domains, migration experiments for the expert models to solve problems in the temporal domain different from those they were designed for, and exploratory experiments where Shared-STP performed both tasks using the same set of weights after a single round of alternating training. We trained Independent-STP as an ablation experiment.

The results show that in steady-state prediction, Shared-STP successfully identified the dominant flow patterns within the physical space, achieving numerical accuracy 7.87% superior to that of Independent-STP using 24.05% less trainable parameters. But in spatiotemporal inference, Shared-STP performed an accuracy in single-step forecasting 11.91% inferior to that of Independent-STP and a divergence coefficient in autoregressive extrapolation 33.91% greater than that of Independent-STP. There is a trade-off between GPU memory optimization, generalization ability, prediction accuracy, and extrapolation stability.

In the future studies, we will further investigate the impact of the shared and branched parameter ratios of the processor on model performance and training consumption, and explore the balance between capturing similar physical patterns and representing different geometric details. We will incorporate physical constraints into the STP model to prevent counterintuitive solutions.